\documentclass[11pt,a4paper]{article}
\usepackage[T1]{fontenc}
\usepackage[utf8]{inputenc}
\usepackage[textwidth=162mm,hcentering,top=20.0mm,bottom=22.0mm,footskip=11mm]{geometry}
\usepackage{newtxtext}

\makeatletter
\def\qhv@scale{.91}
\makeatother
\usepackage{amsmath}
\usepackage{newtxmath}
\usepackage[final]{microtype}
\usepackage{graphicx}
\usepackage{fix-cm}
\usepackage{placeins}
\usepackage{xcolor}
\definecolor{linkblue}{HTML}{204C60}
\usepackage{siunitx}
\usepackage{titlesec}
\let\standardnormalsize\normalsize
\renewcommand{\normalsize}{\standardnormalsize\fontsize{11.8}{15.15}\selectfont}
\AtBeginDocument{\normalsize}
\definecolor{headingink}{HTML}{183840}
\newcommand{\captionbreak}{\par\vspace{2pt}\noindent\ignorespaces}

\titleformat{\section}{\sffamily\fontsize{16}{19}\selectfont\bfseries\color{headingink}}{}{0pt}{}
\titleformat{\subsection}{\sffamily\fontsize{12.5}{15.2}\selectfont\bfseries}{}{0pt}{}
\titlespacing*{\section}{0pt}{2.7ex plus .4ex minus .2ex}{.85ex}
\titlespacing*{\subsection}{0pt}{2.0ex plus .3ex minus .15ex}{.65ex}
\newcommand{\authorheading}[1]{\begingroup
  \titleformat{\section}{\sffamily\fontsize{12.5}{15.2}\selectfont\bfseries}{}{0pt}{}\section{#1}\endgroup\noindent\ignorespaces}
\usepackage{caption}
\DeclareCaptionFont{readingcaption}{\fontsize{10.6}{12.85}\selectfont}
\usepackage[numbers,super,sort&compress]{natbib}
\usepackage[unicode,bookmarksnumbered=false,colorlinks,allcolors=linkblue,
  linktoc=all,pdfdisplaydoctitle]{hyperref}
\hypersetup{pdftitle={Division of labour in soft electrostatic muscles},
  pdfauthor={Amirhossein Kazemipour, Misato Sonoda, Thomas J. K. Buchner, Louis Sikkema, Ronan Hinchet, Robert K. Katzschmann}}
\usepackage[nameinlink,noabbrev]{cleveref}
\crefname{figure}{Fig.}{Figs.}\Crefname{figure}{Fig.}{Figs.}
\crefname{table}{Table}{Tables}\Crefname{table}{Table}{Tables}
\newcommand{\REMUS}{\textsc{REMUS}}
\newcommand{\DualREMUS}{Dual \textsc{REMUS}}
\providecommand{\doi}[1]{\url{https://doi.org/#1}}
\providecommand{\bibinfo}[2]{#2}
\usepackage{fancyhdr}
\pdftrailerid{}
\begin{document}
\begingroup
\raggedright
{\fontsize{31}{33}\selectfont\bfseries Division of labour\\in soft electrostatic muscles\par}
\vspace{5pt}
{\fontsize{11.75}{14.5}\selectfont
Amirhossein Kazemipour\textsuperscript{1}, Misato Sonoda\textsuperscript{1,2},
Thomas J.\,K. Buchner\textsuperscript{1},\\
Louis Sikkema\textsuperscript{1}, Ronan Hinchet\textsuperscript{1},
Robert K. Katzschmann\textsuperscript{1,*}\par}
\vspace{2pt}
{\sffamily\small
\textsuperscript{1}Soft Robotics Lab, ETH Zurich, Zurich, Switzerland\quad
\textsuperscript{2}The University of Tokyo, Tokyo, Japan\\
\textsuperscript{*}Correspondence: \href{mailto:rkk@ethz.ch}{rkk@ethz.ch}\par}
\endgroup
\par\vspace{4pt}{\color{headingink!45}\hrule height .45pt}\vspace{4pt}
\pdfbookmark[1]{Abstract}{abstract}
\begingroup\fontsize{11.55}{13.45}\selectfont\noindent {\sffamily\bfseries\color{headingink}Abstract}\enspace Soft robots in contact must move, hold position and yield, but these functions often remain coupled within one actuator. For short-stroke artificial muscles, this coupling limits travel under load and ties holding and yielding to the same actuator response. Here we show that soft muscles can separate these functions when the element carrying the load between strokes is a separately commanded clutch. Electrohydraulic pouches provide short strokes, and electrostatic clutches ratchet the load along a carrier, hold it with the pouches off, lower it stepwise, release it or yield at a set force; current-derived self-sensing triggers release or yielding without a separate online force sensor. The architecture operates in a tendon-routed elbow, a continuous-track crawler, a phase-offset stack and an elastic-return variant. Because the clutches that hand off the load also hold it, lower it and yield at an adjustable force, ratcheting soft muscles combine long travel with selectable interaction.\par\endgroup

\section{Introduction}
Soft robots grasp, push and manipulate objects with deformable bodies, so their actuators must carry load while moving, hold position with little power and yield under external contact. Soft artificial muscles can contract under load while remaining compliant. Like their biological counterparts, they can work in antagonistic pairs, generating joint torque through differences in activation and tuning joint stiffness through co-contraction\cite{KazemipourRoboSoft2026}. Within an individual actuator, the same deformable structure typically generates stroke, carries the load and sets interaction stiffness. This coupling appears across dielectric elastomers\cite{Pelrine2000}, pneumatic artificial muscles\cite{Chou1996}, shape-memory alloy actuators\cite{Jani2014} and hydraulically amplified self-healing electrostatic (HASEL) actuators\cite{Acome2018,Kellaris2019_EML}. Can a soft actuator separate stroke generation from holding and yielding under load?

\looseness=-1 Stacking electrostatic and electrohydraulic actuators can extend motion, but force, stroke and holding remain mechanically coupled\cite{Duduta2016,Leroy2021}. Electrostatic clutches can hold, release, slip at a controlled force or tune mechanical impedance\cite{Diller2018,Hinchet2022,Lee2025_ESclutch}. Clutched transmissions engage elastic elements\cite{Krimsky2024,Rouse2014}, route one motorized shaft to several tendons\cite{Aksoy2026} or brake an actuator in parallel when its own sensing detects backsliding or overload\cite{Choi2024_IJRR}. Series-clutched electrohydraulic muscles can compensate tendon slack\cite{kazemipour2025stretchable}, and an antagonistic pair can track a target elbow angle using a learned model and angle feedback\cite{Bettini2026}. In these systems, however, the clutch gates, latches or brakes a drive that itself produces the travel, rather than ratcheting load over long travel. Ratcheting and sliding-filament actuators accumulate short strokes and hold the output between them with one-way pawls, pressure-operated valves that rectify the pumped fluid flow, or electrostatic zipping heads that share their adhesion voltage with the stroke drive\cite{Cho2020_RIPA,Goedecke2013_RatchetHydraulic,Cho2019_SlidingFilament,Garrad2022_DLZR}. In the ratchet-integrated pneumatic actuator (RIPA), for example, independent mini-bags push the rigid pawls off the rack, either to release the load or to place the pressurized muscle in series with it as the source of compliance; controlled relaxation is proposed through an antagonistic pair\cite{Cho2020_RIPA}. Commanded clamps that alternate with strokes move a shuttle in electrostatic inchworm motors and a soft body in climbing robots with dielectric-elastomer muscles and electroadhesive feet\cite{Yeh2002_Inchworm,Gu2018}. A shape-memory-alloy inchworm crawler uses ratchet feet to provide ground friction during repeated body contractions\cite{Shi2019_Inchworm}. These interfaces anchor successive strokes. Biological muscle provides an architectural analogue: repeated cycles of attachment, pull, detachment and reset along shared filaments coordinate local force generation into macroscopic load-bearing output\cite{Huxley1954,HuxleyHanson1954,Powers2021}.

\begin{figure}[!b]
\centering
\includegraphics[width=\linewidth]{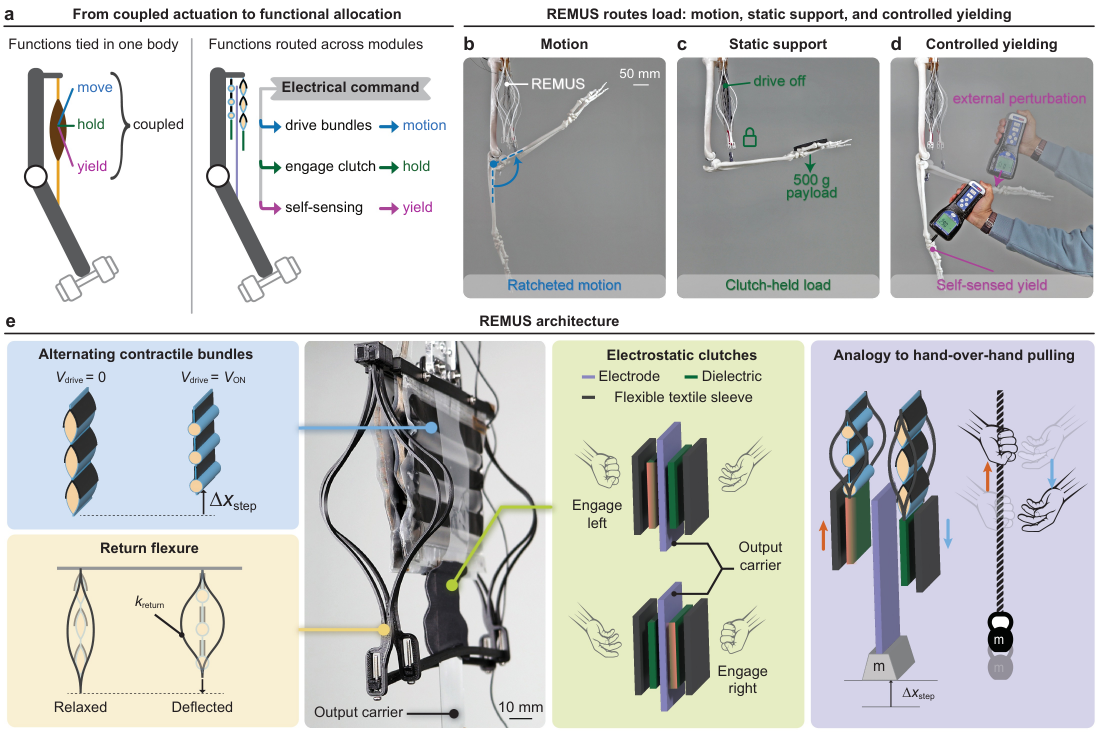}
\caption{\textbf{Functional allocation of motion, static support and yielding across electrically commanded modules in the REMUS soft load-path architecture.}\protect\captionbreak{} \textbf{a,} Conceptual contrast: in most soft actuators (left), the move, hold and yield functions share one deformable body; in REMUS (right), contractile bundles generate motion, electrostatic clutches support load and set yielding force, and self-sensing feedback triggers the selected yielding response. \textbf{b--d,} The same tendon-routed elbow exercises the three output states. \textbf{b,} Motion: a ratcheted lift of the forearm under alternating clutch handoffs (scale bar, \SI{50}{\milli\metre}). \textbf{c,} Static support: with the contractile modules de-energized, the engaged clutches hold a \SI{500}{\gram} distal payload. \textbf{d,} Controlled yielding: under external perturbation, current-derived self-sensing feedback triggers an AC clutch drive that lets the joint yield while pushed and hold when the push stops. \textbf{e,} REMUS hardware. Two alternating contractile bundles deflect by \(\Delta x_{\text{step}}\) under drive voltage \(V_{\text{drive}} = V_{\text{ON}}\) and return to their starting length under \(V_{\text{drive}} = 0\) via return flexures of stiffness \(k_{\text{return}}\). Each electroadhesive clutch pad engages the output carrier when commanded. The bundles and clutches operate in an alternating four-phase cycle that follows a hand-over-hand pulling analogy (right): one bundle pulls while the other resets, transferring load to the carrier through clutch engagement. Scale bar in the hardware photograph, \SI{10}{\milli\metre}. Fabrication and drive conditions are described in Methods, ``Device fabrication and assembly'' and ``Electrical drive and control''.\label{fig:figure1}}
\end{figure}

\looseness=-1 An engineered soft analogue requires the same division of roles: a contractile module that works over a short favourable stroke, a reset path that prepares the next stroke, and a clutch that holds, transfers and releases load between modules. The Ratcheting Electrostatic Muscle Systems (\REMUS{}) architecture implements this division of labour on a single compliant load path: electrohydraulic pouches generate repeatable short-stroke contraction\cite{Kellaris2018,Wang2020,Gravert2024,Rothemund2021}, electrostatic clutches electrically capture, release and transfer load along a shared output carrier\cite{Diller2018,Krimsky2024}, and pouch-current feedback provides intrinsic sensing for preselected contact-response policies\cite{Ly2021,Vogt2024,Sonoda2026}. The central advance is that, in a soft muscle, the clutch that carries the load between strokes also sets the contact response: commanded separately from the contractile drive, it holds, lowers or releases the load or lets it yield at a set force.

These roles define three electrically commanded output states (\Cref{fig:figure1}). In the move state, alternating clutch engagement ratchets short pouch contractions into long load-bearing travel along a shared output carrier. In the hold state, the engaged clutch supports static load with the contractile modules de-energized. Under external contact, the engaged clutch resists by default, or current-derived self-sensing triggers a preselected full release or controlled yielding without a separate online force sensor. Tests in a tendon-routed elbow, a continuous-track crawler, a phase-offset stack and an elastic-return reset variant then show that carrier geometry, reset element and cycle timing can change while preserving the same load-routing rule.

\section{Results}

\subsection{Ratcheting extends loaded travel}

\begin{figure}[!ht]
\centering
\includegraphics[width=\linewidth]{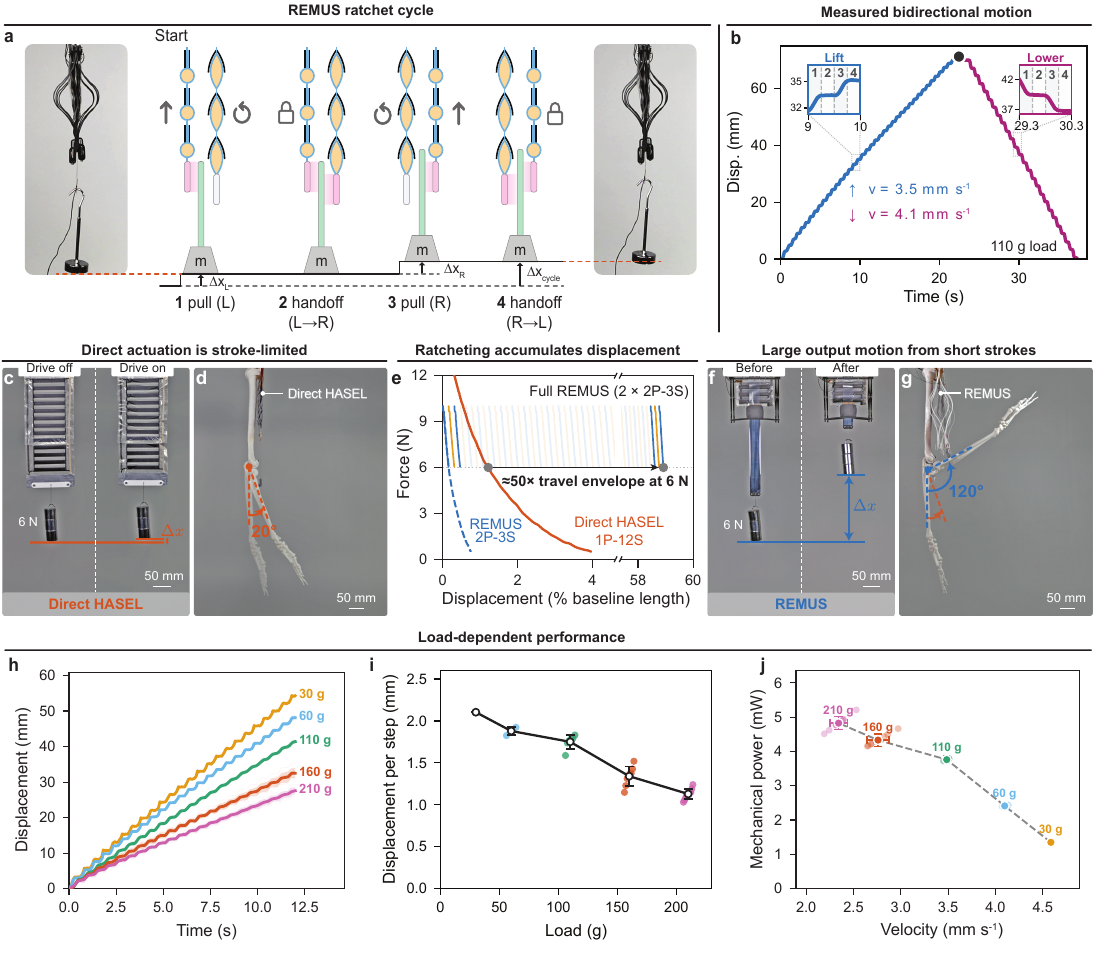}
\caption{\textbf{Ratcheting extends loaded travel at fixed pouch inventory.}\protect\captionbreak{} \textbf{a,} Four-phase pull--handoff cycle; alternating branches and clutch handoffs accumulate displacement along the carrier. Upward arrows mark the branch that contracts and lifts the carrier; circular arrows mark the released branch returning to its starting length; padlocks mark the branch that has just pulled, held contracted with its clutch engaged while the opposite clutch engages; pink pads are engaged clutches. \textbf{b,} Bidirectional single \REMUS{} motion at \SI{110}{\gram}, with 1-s zoom insets; lift speed \SI{3.5}{\milli\metre\per\second} (s.d. \(<\SI{0.1}{\milli\metre\per\second}\)) and lower speed \(4.1\pm0.3\)~\si{\milli\metre\per\second} (means and s.d. across \(n=3\) independent bidirectional runs). \textbf{c,} Direct 12-pouch 1P--12S stack under the \SI{6}{\newton} benchmark (scale bar, \SI{50}{\milli\metre}). \textbf{d,} Separate 32-pouch direct 4P--8S elbow comparator reaches \ang{20} (scale bar, \SI{50}{\milli\metre}). \textbf{e,} Force vs displacement, normalized to baseline length, for the direct 1P--12S baseline (orange), single-side \REMUS{} 2P--3S branch (blue) and full \REMUS{} (\mbox{2\,\(\times\)\,2P--3S}) carrier-bounded envelope (tiled blue and amber branch curves). The measured curves show representative shortening branches. The span statistics use \(n=4\) branches from the direct stack and \(n=3\) from the single-side module, each within one recording. At \SI{6}{\newton}, the designed \SI{147}{\milli\metre} envelope was \(48\pm2\times\) the \(3.1\pm0.1\)~\si{\milli\metre} above-\SI{6}{\newton} direct-stack span. \textbf{f,} Full \REMUS{} travel under the same benchmark (scale bar, \SI{50}{\milli\metre}). \textbf{g,} \REMUS{} elbow (\mbox{2\,\(\times\)\,2P--8S}) with the same 32-pouch electrohydraulic inventory as \textbf{d}, reaching \ang{120} (scale bar, \SI{50}{\milli\metre}). \textbf{h,} Output displacement vs time at payloads of \SIlist{30;60;110;160;210}{\gram}. Lines show means; shading shows s.d. where \(n>1\). \textbf{i,} Per-run step size vs payload (coloured markers, individual runs; black markers, means \(\pm\) s.d.). \textbf{j,} Mean mechanical output power vs output speed. For \textbf{h--j}, retained runs were \(n=1,3,6,8,10\), by increasing payload; error bars show s.d. where \(n>1\). Methods: ``Mechanical characterization'' and ``Modelling and data analysis''.\label{fig:figure2}}
\end{figure}

\REMUS{} converts a fixed electrohydraulic pouch inventory (the count of electrohydraulic pouches across all contractile elements) into a long load-bearing travel envelope by re-indexing short contractile strokes along an output carrier (\Cref{fig:figure2}). Topology labels use \(P\) for pouch stacks in parallel and \(S\) for pouches in series within each stack. The full \REMUS{} unit comprises two alternating 2P--3S submodules (\mbox{2\,\(\times\)\,2P--3S}), the same 12-pouch inventory as the direct 1P--12S, 2P--6S, 3P--4S and 4P--3S stacks against which it is compared. The \SI{6}{\newton} load benchmark quantifies this effect through the above-\SI{6}{\newton} span, defined as the displacement range over which measured force remained at or above \SI{6}{\newton}. Under this metric, the matched 12-pouch \REMUS{} has a designed \SI{147}{\milli\metre} carrier-bounded travel envelope, approximately \(50\times\) (\(48\pm2\times\)) the \(3.1\pm0.1\)~\si{\milli\metre} span of the length-matched direct electrohydraulic stack (\Cref{fig:figure2}e). The \REMUS{} envelope re-indexes the corresponding single-branch span (\(0.37\pm0.03\)~\si{\milli\metre}) along a carrier that corresponds to \SI{59}{\percent} of the matched relaxed length. This 59\% travel fraction follows from the carrier length chosen to match the direct stack; with the same modules and clutches, a longer carrier adds an equal length of travel (Supplementary Note~2). Travel is thus set by the carrier length rather than by pouch strain.

The four-phase alternating pull--handoff cycle produces this travel gain (\Cref{fig:figure2}a; Supplementary Note~1 and Supplementary Movie~1). Each contraction remains within the high-force, repeatable region of the electrohydraulic operating range. During handoff, the opposite clutch holds the output carrier before the next pull begins. Slip-free handoff therefore depends on the clutch holding margin and engagement timing. The same re-indexing principle carried over to a separate pouch-matched elbow demonstration: the direct 4P--8S electrohydraulic comparator swung the joint by \ang{20}, whereas the inventory-matched \REMUS{} (\mbox{2\,\(\times\)\,2P--8S}) ratcheted it through \ang{120} (\Cref{fig:figure2}d,g and Supplementary Movie~2).

At fixed pouch budget and relaxed end-to-end actuator length, the benchmark isolates architectural re-indexing. Among the tested direct topologies, the 1P--12S stack produced the largest displacement at \SI{6}{\newton} and served as the displacement-favouring baseline (shortening-branch peak force \(18.6\pm0.4\)~\si{\newton}; Supplementary Note~2); the topology comparison is shown in Supplementary Fig.~1a,b. The single-side \REMUS{} 2P--3S branch reached a peak force of \(10.3\pm0.8\)~\si{\newton}, which sets the contractile-force reference for the clutch margin. On the actuator-component mass basis, the full \REMUS{} unit was \SI{1.3}{\gram} (\SI{4.3}{\percent}) heavier than the matched-pouch direct baseline (Supplementary Table~4).

A single \REMUS{} unit lifted loads of \SIrange{30}{210}{\gram} (\Cref{fig:figure2}h) and lowered \SI{110}{\gram} stepwise with the same hardware (\Cref{fig:figure2}b): in lowering, each submodule relaxes while its clutch is engaged and contracts while it is released, so at least one clutch carries the load throughout (Supplementary Fig.~2b). Per-run step size decreased from \SI{2.1}{\milli\metre} at \SI{30}{\gram} to \SI{1.1}{\milli\metre} at \SI{210}{\gram} (\Cref{fig:figure2}i and Supplementary Table~5), so more cycles were required to reach a target displacement. At a representative \SI{110}{\gram} operating point, the unit delivered about \SI{3.8}{\milli\watt} of average lifting output power (\Cref{fig:figure2}j); lifting and lowering speeds were about \SI{3.5}{\milli\metre\per\second} and \SI{4.1}{\milli\metre\per\second}, respectively (\Cref{fig:figure2}b), with gravity assisting the descent stroke. Normalized by the \SI{249.6}{\milli\metre} per-stage length reference, the fastest single-unit lifting runs reached about \SI{2.4}{\percent\per\second} at \SI{30}{\gram} with a nominal duration of \SI{150}{\milli\second} per pull or handoff phase (Supplementary Fig.~10).

\subsection{Clutches support static load}

\begin{figure}[!ht]
\centering
\includegraphics[width=\linewidth]{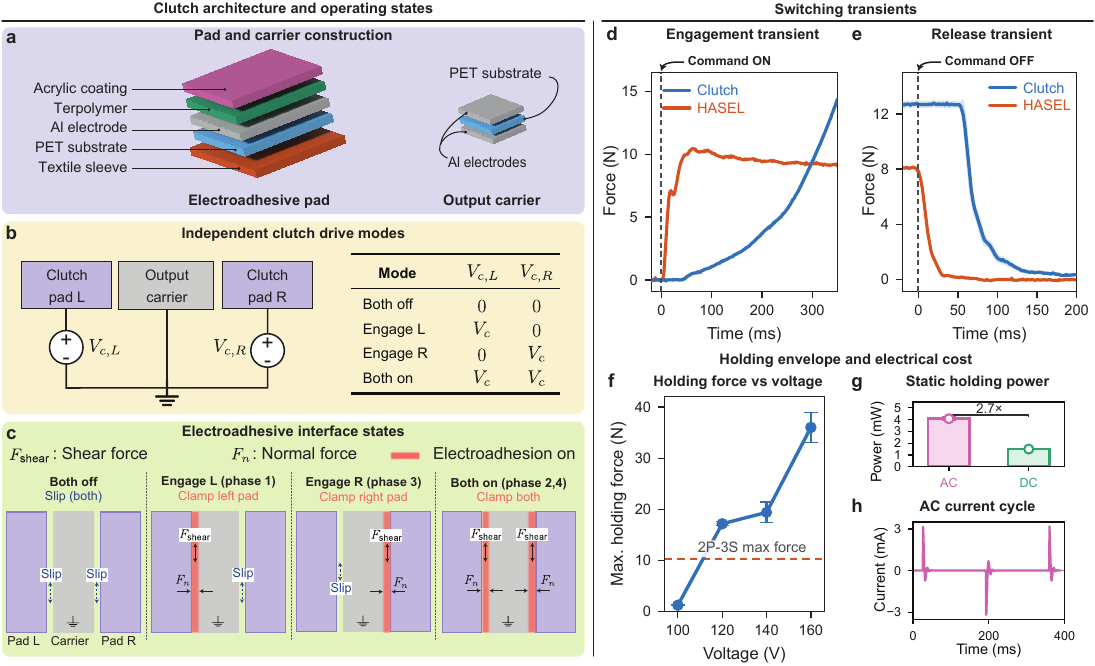}
\caption{\textbf{Electrostatic clutches route load and hold position at milliwatt power.}\protect\captionbreak{} \textbf{a,} Pad and carrier construction: aluminium electrodes on polyethylene terephthalate (PET), terpolymer dielectric and acrylic overlayer. \textbf{b,} Independent clutch drive modes. Two pads (\(V_{\text{c,L}}\), \(V_{\text{c,R}}\)) are commanded against a grounded carrier, giving four states (table): both released, left engaged, right engaged or both engaged. \textbf{c,} Interface-state schematics. Shear (\(F_{\text{shear}}\)) and normal (\(F_n\)) force directions illustrate clamping and slip. \textbf{d,} Engagement transient (Command ON): clutch force reaches the peak of the tested HASEL reference at about \SI{0.3}{\second} (blue, clutch; orange, HASEL pull reference). \textbf{e,} Release transients (Command OFF; colours as in d). In d,e, lines show means and bands show population s.d. across the contributing trials or activations. The clutch traces use \(n=3\) trials from three runs at every plotted time (\SI{30}{\milli\metre} by \SI{40}{\milli\metre} pads, \SI{120}{\volt}, \SI{10}{\milli\second} polarity-switching period). The HASEL traces use \(n=6\) activations from two runs (2P--8S, \SI{6}{\kilo\volt}), except at the two endpoints in \textbf{d}: \(n=2\) at \SI{-20}{\milli\second} and \(n=3\) at \SI{350}{\milli\second}. \textbf{f,} Holding force vs clutch voltage with a \SI{100}{\milli\second} polarity-switching AC drive. At \SI{160}{\volt}, the clutch reaches \(36\pm3\)~\si{\newton}, \(3.5\times\) the single-side 2P--3S branch peak (dashed line, \(10.3\pm0.8\)~\si{\newton}; mean \(\pm\) s.d. across \(n=3\) shortening branches within one recording). Clutch points and error bars show means \(\pm\) s.d. across \(n=6\) trials per voltage. \textbf{g,} Static holding power: \(4.1\pm0.1\)~\si{\milli\watt} for \SI{160}{\volt} AC at \SI{3}{\hertz} and \SI{1.5}{\milli\watt} for DC (s.d. \(<\SI{0.1}{\milli\watt}\); \(n=3\) runs per drive mode; bars show means and error bars show s.d.). \textbf{h,} Representative \SI{160}{\volt} AC current trace. Methods: ``Mechanical characterization''; statistical units are in Supplementary Table~5.\label{fig:figure3}}
\end{figure}

In the \REMUS{} load path, clutches hand off the carrier between strokes and then support the ratcheted output when the contractile modules are de-energized. Under DC drive, an engaged clutch maintained this static hold with about \SI{1.5}{\milli\watt} of clutch-only power (\Cref{fig:figure3}g). With a square-wave AC source under the same static-hold condition, the clutch consumed about \SI{4.1}{\milli\watt} (\(2.7\times\) the DC cost; \Cref{fig:figure3}g,h). Holding force scaled with clutch voltage: at \SI{160}{\volt} with a \SI{100}{\milli\second} polarity-switching period, the engaged clutch reached \(36\pm3\)~\si{\newton} (\Cref{fig:figure3}f), \(3.5\times\) the single-side 2P--3S contractile branch peak force of \(10.3\pm0.8\)~\si{\newton}. Under DC drive at \SI{160}{\volt}, the clutch capacity was \(21\pm5\)~\si{\newton}, about twice the branch peak (Supplementary Fig.~3c). Supplementary Note~2 links this measured force margin to pouch geometry, clutch construction and the force balance during pulling, handoff, holding and reset.

The clutch interface that provides this margin uses two electroadhesive pads commanded independently against a grounded output carrier (\Cref{fig:figure3}a,b). The four command states are: both pads released to let the carrier slide, either pad engaged to hold one side, or both pads engaged to clamp the carrier (\Cref{fig:figure3}c). Because handoff only works if load is transferred before slip, engagement and release transients set the feasible phase durations (\Cref{fig:figure3}d,e). Release was faster than the engagement rise in the measured transients; the voltage--period timing and holding-force maps are shown in Supplementary Fig.~3.

At robot scale, this clutch-supported state held a tendon-routed elbow with a \SI{500}{\gram} distal payload while the contractile modules were de-energized (\Cref{fig:figure4}a and Supplementary Movie~2). At \ang{97}, the payload and \SI{130}{\gram} forearm, hand and moving roller correspond to an estimated total static joint moment of about \SI{1.5}{\newton\metre} (Supplementary Methods, ``Robotic arm fabrication'').

\subsection{Self-sensing triggers controlled yielding}

\begin{figure}[!ht]
\centering
\includegraphics[width=\linewidth]{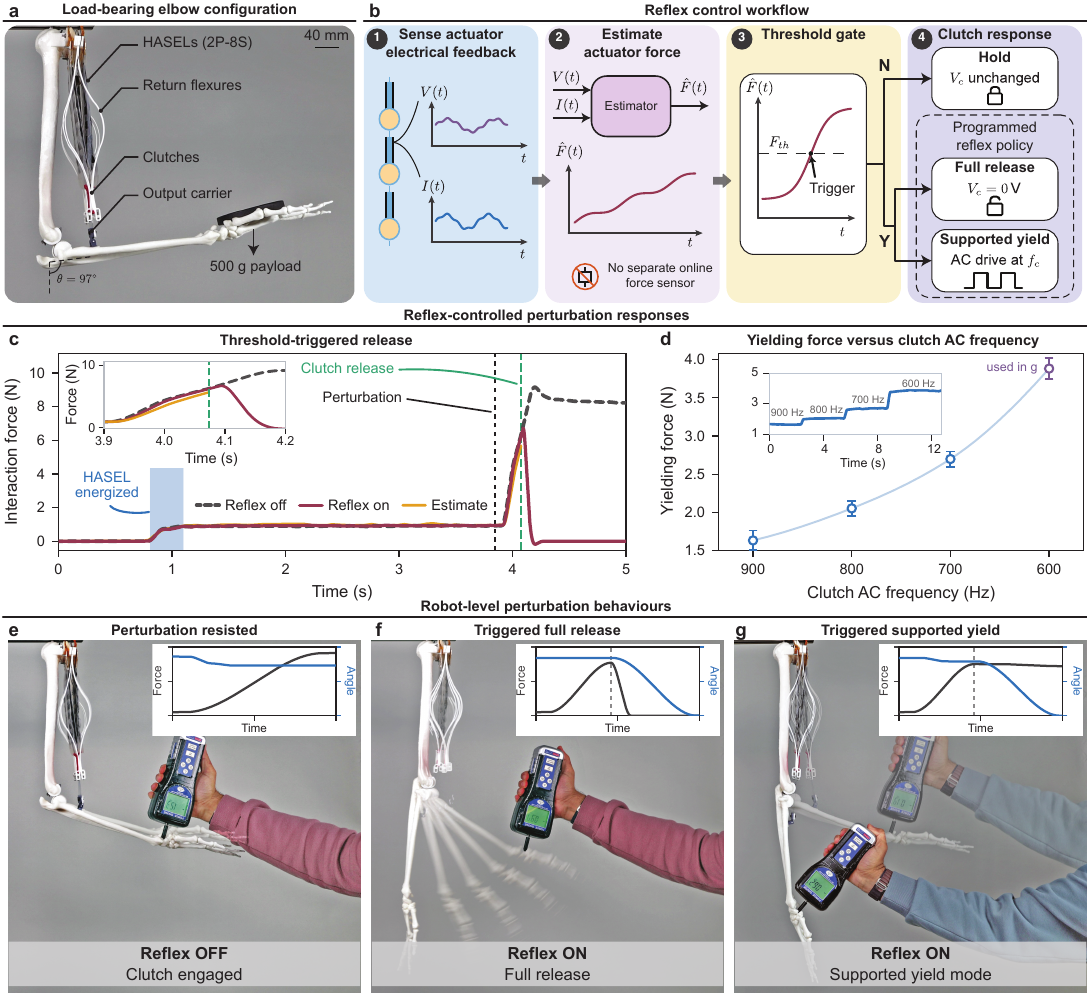}
\caption{\textbf{Self-sensing triggers controlled yielding without a separate online force sensor.}\protect\captionbreak{} \textbf{a,} Load-bearing tendon-routed elbow with two alternating 2P--8S electrohydraulic submodules, holding a \SI{500}{\gram} distal payload (\(\theta=\ang{97}\); estimated total static joint moment, about \SI{1.5}{\newton\metre}; scale bar, \SI{40}{\milli\metre}). \textbf{b,} Force-estimator workflow on the bench. The driven actuator is sampled on the high-voltage line: \(V(t)\) is recorded and current \(I(t)\) feeds the estimator \(\hat{F}(t)\). The threshold gate compares \(\hat{F}(t)\) with \(F_{\mathrm{th}}\); crossing latches the preselected release or supported-yield policy. In the clutch response, \(V_c\) is the clutch voltage and \(f_c\) is the frequency of the square-wave AC clutch drive in supported-yield mode (\Cref{fig:figure4}d). \textbf{c,} Bench interaction force with release disabled (grey) or enabled with a \SI{3}{\newton} threshold (red). The orange curve shows a retrospective fit to these runs. \textbf{d,} Plateau yielding force vs clutch AC frequency in supported-yield mode (square-wave drive; nominal controller setting \SI{0.20}{\kilo\volt}; constant pulling speed): \(1.6\pm0.1\), \(2.1\pm0.1\), \(2.7\pm0.1\) and \(3.9\pm0.1\)~\si{\newton} at \SIlist{900;800;700;600}{\hertz} (\(n=3\) runs per frequency; means \(\pm\) s.d.). Pale line, interpolation; inset, mean force during the frequency steps. \textbf{e--g,} Robot-level elbow demonstrations. \textbf{e,} Reflex disabled: the engaged clutch resists perturbation and the elbow holds. \textbf{f,} Release policy: threshold crossing drops the clutch to \SI{0}{\volt} and the elbow descends under gravity. \textbf{g,} Supported-yield policy at \SI{600}{\hertz}: the elbow yields while pushed and holds when the push stops. Insets in e--g are schematic force and angle traces. Methods: ``Current-based force estimation''; statistical units are in Supplementary Table~5.\label{fig:figure4}}
\end{figure}

The same elbow was used to test whether intrinsic electrical self-sensing could trigger preselected clutch policies during robot-level interaction (\Cref{fig:figure4}a). This tendon-routed forearm was driven through two 2P--8S electrohydraulic submodules, two clutches and a shared output carrier; this 32-pouch inventory matched the direct 4P--8S baseline (\Cref{fig:figure2}d). Each submodule was driven and sensed on the same high-voltage line. On the bench, a regressor converted pouch current into an estimate of actuator-side tensile force for threshold-triggered clutch release (\Cref{fig:figure4}b,c). In the displayed held-out validation sweep, the maximum per-speed root-mean-square error was \SI{0.64}{\newton} over perturbation speeds of \SIrange{1.5}{10}{\milli\metre\per\second} and active loading forces between \SI{0.3}{\newton} and \SI{8.7}{\newton} (Supplementary Fig.~4 and Supplementary Table~5).

On the bench, the clutch released when the online force estimate crossed \SI{3}{\newton}, and the measured force fell (\Cref{fig:figure4}c). With the reflex disabled, the engaged clutch resisted the perturbation and the elbow held its configuration (\Cref{fig:figure4}e). With the reflex enabled and the post-trigger command set to release, threshold crossing dropped the clutch voltage to \SI{0}{\volt} and the elbow descended under gravity (\Cref{fig:figure4}f). The force-estimation errors in Supplementary Fig.~4 were calculated from held-out bench trials.

To produce controlled yielding, the post-trigger command latched the clutch into a square-wave AC drive. In a bench sweep at constant pulling speed with the pouches de-energized, the plateau yielding force decreased as frequency increased, from \(3.9\pm0.1\)~\si{\newton} at \SI{600}{\hertz} to \(1.6\pm0.1\)~\si{\newton} at \SI{900}{\hertz} (\Cref{fig:figure4}d). Clutch frequency set the yielding force open-loop. The elbow demonstration in \Cref{fig:figure4}g therefore used the \SI{600}{\hertz} command, which gave the largest supported plateau in the sweep.

Together, these three operating modes let the same elbow resist a perturbation with the reflex disabled (\Cref{fig:figure4}e) and, with the reflex enabled, release (\Cref{fig:figure4}f) or yield at a set force (\Cref{fig:figure4}g) through one self-sensing input and clutch-command interface (Supplementary Movie~3).

\subsection{Architecture transfers across designs}

\begin{figure}[!ht]
\centering
\includegraphics[width=\linewidth]{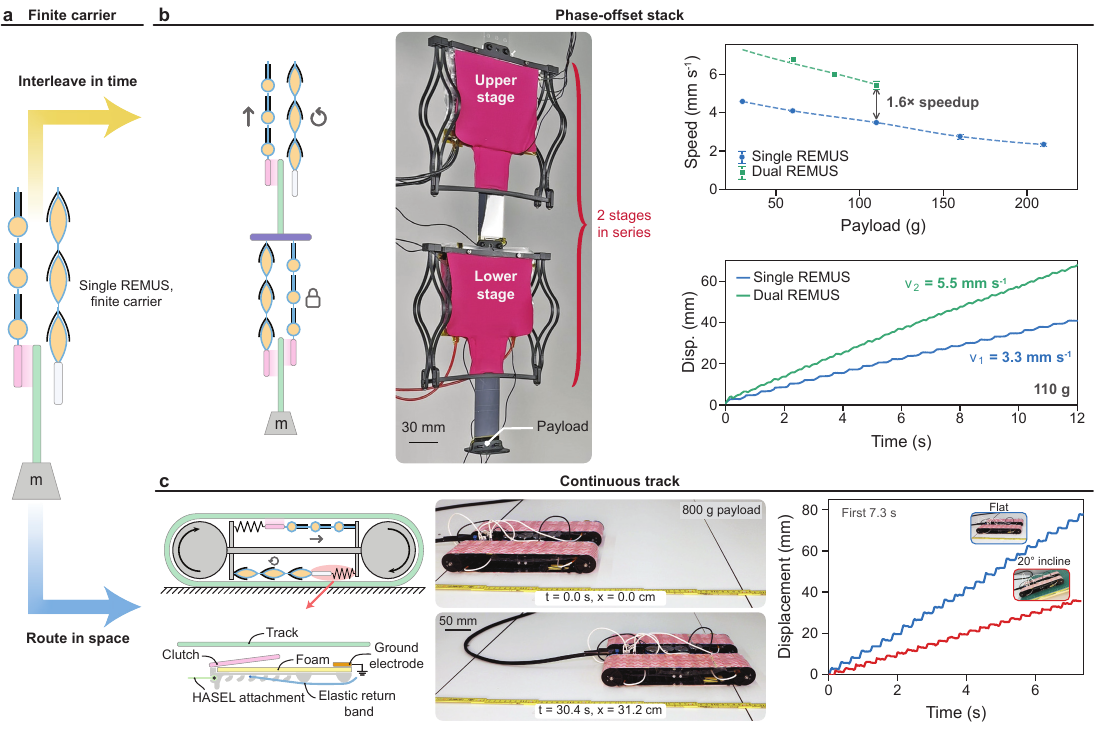}
\caption{\textbf{REMUS extends through phase-offset stages and a continuous-track interface.}\protect\captionbreak{} \textbf{a,} Single-unit baseline: one \REMUS{} re-indexes contractile strokes along a finite carrier. Two extensions follow: interleaving the pull--handoff sequence in time (panel b) and routing it in space (panel c). \textbf{b,} Phase-offset stack. Two \REMUS{} stages offset by one global phase (a control interval shared by both stages) alternate pull and handoff (schematic; photograph scale bar, \SI{30}{\milli\metre}). Dashed curves show interpolation of the single-stage measurements (blue) and the two-stage model fitted to the \DualREMUS{} points (green; Supplementary Note~4). Mean lift speed vs payload for single \REMUS{} (blue) and \DualREMUS{} (green) shows \(1.7\times\) speedup at \SI{60}{\gram} (\(6.8\pm0.1\)~\si{\milli\metre\per\second}) and \(1.6\times\) at \SI{110}{\gram} (\(5.5\pm0.2\)~\si{\milli\metre\per\second}; means \(\pm\) s.d.). Single-unit run counts were \(n=1,3,6,8,10\) at \SIlist{30;60;110;160;210}{\gram}; dual counts were \(n=5,3,2\) at \SIlist{60;85;110}{\gram}. Representative \SI{110}{\gram} traces (individual runs, not means) show slopes \(\bar{v}_1 = \SI{3.3}{\milli\metre\per\second}\) (single) and \(\bar{v}_2 = \SI{5.5}{\milli\metre\per\second}\) (dual). \textbf{c,} Continuous-track crawler. The conducting track acts as locomotion surface and grounded passive clutch electrode; frame-anchored elastic return bands replace printed poly(lactic acid) (PLA) flexures as the reset element. Photographs show an \SI{800}{\gram} payload at \(t=\SI{0.0}{\second}\) and \(t=\SI{30.4}{\second}\), after \SI{31}{\centi\metre} flat-ground travel (scale bar, \SI{50}{\milli\metre}). Right, the first \SI{7.3}{\second} of displacement on flat ground (blue, \SI{10}{\milli\metre\per\second} over the full \SI{30.4}{\second} run) and a \ang{20} incline (red, \SI{4.9}{\milli\metre\per\second}), both with the same \SI{800}{\gram} payload; one video-tracked trial per terrain. Methods: ``Demonstration measurements''; model details: Supplementary Note~4 and Supplementary Fig.~5c,d.\label{fig:figure5}}
\end{figure}

The single linear \REMUS{} unit routes one alternating pull--handoff sequence along a finite carrier (\Cref{fig:figure5}a). Two extensions preserve the functional roles of electrohydraulic contraction and electrostatic clutching: interleaving the pull--handoff sequence in time across phase-offset stages (\Cref{fig:figure5}b) and routing the sequence in space along a continuous track (\Cref{fig:figure5}c). Supplementary Movie~4 shows the continuous-track crawler in \Cref{fig:figure5}c; Supplementary Movie~5 shows the \DualREMUS{} hoist in \Cref{fig:figure5}b.

The temporal extension used two \REMUS{} stages offset by one global phase, so their pull phases alternated and a pull opportunity was available in every global phase (\Cref{fig:figure5}b; Supplementary Note~3 and Supplementary Fig.~5a,b). The two-stage \DualREMUS{} assembly increased matched-payload lifting speed by \(1.7\times\) at \SI{60}{\gram} and \(1.6\times\) at \SI{110}{\gram}, with \DualREMUS{} mean lift speeds of \(6.8\pm0.1\) and \(5.5\pm0.2\)~\si{\milli\metre\per\second}, respectively (means \(\pm\) s.d.; Supplementary Table~5). In the representative \SI{110}{\gram} recordings, the single unit nearly stopped between pulls, whereas \DualREMUS{} made a net advance in every global phase. Its velocity variation relative to the mean was 32\% lower (0.84 versus 1.23 at \SI{100}{\milli\second} resolution; Supplementary Fig.~11). The maximum \DualREMUS{} mean speed corresponds to about \SI{1.4}{\percent\per\second} using the two-stage \SI{499.2}{\milli\metre} length reference. Clutch engagement timing (\Cref{fig:figure3}d) sets the timing scale of the interleaved schedule, and the speed analysis used recorded output displacement rather than step counts (Supplementary Note~4 and Supplementary Fig.~5c,d).

The spatial extension routed the alternating pull--handoff sequence onto a continuous-track interface, producing a crawling embodiment with an \SI{800}{\gram} payload, approximately \(1.8\times\) its \SI{0.45}{\kilo\gram} empty mass (Supplementary Table~4). The track served as both the locomotion surface and the grounded passive clutch electrode (\Cref{fig:figure5}c), so a single repeating clutch--track interface replaced the finite carrier of the linear unit. The crawler architecture and four-phase locomotion cycle are detailed in Supplementary Fig.~6. On flat ground, the crawler advanced \SI{31}{\centi\metre} at \SI{10}{\milli\metre\per\second}; on a \SI{20}{\degree} incline it travelled at \SI{4.9}{\milli\metre\per\second} (\Cref{fig:figure5}c). Frame-anchored elastic return bands replaced the printed PLA flexures used in the linear unit (\Cref{fig:figure5}c), and the same reset-element substitution is documented in a linear lift variant (Supplementary Fig.~7 and Supplementary Movie~6). Together, the phase-offset stack, continuous-track crawler and elastic-return lift variant show that carrier path, stage count and reset element can change, while the alternating pull--handoff sequence and clutch-mediated load routing remain the architecture's load-bearing invariants.

\section{Discussion}

\REMUS{} organizes load-bearing soft actuation as a division in which the contractile modules supply short-stroke motion and separately commanded clutches provide static support, release and yielding at an adjustable force. Contractile electrohydraulic elements set the force margin and per-step displacement; electrostatic clutches preserve position between strokes, define handoff, and carry static load with milliwatt-scale power; and self-sensing feedback can trigger release or controlled yielding without a separate online force sensor. Because the carrier path rather than contractile-element strain sets output travel, the same load-routing rule can be implemented on a finite linear carrier, along a continuous track or across a phase-offset stack while preserving the functional roles of electrohydraulic contraction and electrostatic clutching.

Supplementary Table~6 compares \REMUS{} with direct electrohydraulic and dielectric elastomer actuators\cite{Kellaris2018,Wang2020,Duduta2019} and with ratcheting actuators\cite{Cho2020_RIPA,Garrad2022_DLZR,Cho2019_SlidingFilament}. With the same 12 pouches, the designed \REMUS{} travel at or above \SI{6}{\newton} was about 50 times that of a direct stack. At comparable loads, \REMUS{} lifted faster than the two electrically driven ratchets. A single unit lifted \SI{30}{\gram} at \SI{4.6}{\milli\metre\per\second} and \SI{210}{\gram} at \SI{2.3}{\milli\metre\per\second}, whereas the electrostatic ratchet DLZ-R\cite{Garrad2022_DLZR} lifted \SI{20}{\gram} at \SI{0.5}{\milli\metre\per\second} and a shape-memory-alloy (SMA) ratchet joint\cite{Cho2019_SlidingFilament} reached about \SI{0.4}{\milli\metre\per\second} at every tested load from zero to \SI{1.5}{\kilo\gram}. \REMUS{} also held its load with one engaged clutch drawing \SI{1.5}{\milli\watt} and the pouches off, whereas the SMA joint holds only while one wire stays heated, which we estimate takes about \SI{8}{\watt}. RIPA\cite{Cho2020_RIPA} lifted \SI{5}{\kilo\gram} over more than \SI{250}{\milli\metre} and held the load passively with rigid pawls. In \REMUS{}, separately commanded load-transfer clutches also lower the load and yield by carrier sliding at an adjustable force without lengthening the contractile modules, while pouch-current self-sensing triggers release or yielding; Supplementary Table~6b compares these functions.

The transfer experiments turn the load-routing principle into engineering requirements for future embodiments: the contractile module must supply force margin above the operating load; the clutch interface must reach the required transfer force during handoff and release sufficiently for the branch to reset before its next pull, with holding capacity exceeding contractile pull; the carrier or track path must close on itself or extend to the desired travel; and the sensing channel must be calibrated for the new module geometry and current-monitor chain before force-threshold policies are reused. Looped, rotary or shuttle-style outputs and alternative reset elements must also provide a reset path before the next pull phase. Among prior strategies, electrostatic clutches have served as holding elements, spring-engagement switches in clutched transmissions, brakes with controlled sliding friction, parallel brakes engaged on an actuator force estimate and pulling and latching pairs on a shared motorized shaft\cite{Diller2018,Levine2022,Krimsky2024,Plooij2017,Hinchet2022,Choi2024_IJRR,Aksoy2026}; here a separately commanded clutch sits inside the stroke cycle of a soft muscle and carries the load from stroke to stroke, so the element that turns short strokes into long travel also holds, lowers and releases the load and yields at an adjustable force.

Scaling \REMUS{} up or down uses established design relationships for its contractile modules and clutches. Pouch width tunes available force and pouch length tunes per-stroke displacement, while dielectric thickness and drive voltage shape the electrohydraulic force--displacement curve\cite{Kellaris2019_EML}. Pouches in series add stroke, while parallel stacks increase force when loaded equally\cite{Kellaris2018,Kellaris2019_EML}. Clutch holding capacity is adjusted through contact area, dielectric thickness and voltage\cite{Diller2018}. These components and the reset element are matched to the target load, with clutch holding force above the contractile pull, and carrier length is chosen for the required total output travel (Supplementary Note~2).

Two operating bounds follow from the present implementation. First, the demonstrations are tethered: the electrohydraulic modules require a kilovolt-class supply, whereas the clutches operate at a hundred-volt scale. Lower-voltage electrohydraulic drives of the kind reported by Gravert \textit{et al.}\cite{Gravert2024} ease this bound; full untethering further depends on packaging, power electronics and insulation. Second, the handoff phase sets a dwell time during which neither contractile branch produces net motion, so ratcheted output speed is bounded by the engagement transient at high contractile-module force; faster clutch engagement could shorten this dwell. Stacking stages in series adds their displacements and raises absolute output speed, as the \DualREMUS{} gain at matched payloads shows (\Cref{fig:figure5}b; Supplementary Note~4). The nominal \SI{1}{\second} cycle produces two pull increments separated by handoffs (\Cref{fig:figure2}b), giving intermittent velocity that constrains smooth trajectory tracking and rapid position updates. In \DualREMUS{}, the phase-offset stages provide a pull opportunity in every global phase. Velocity variation relative to the mean was 32\% lower in the representative comparison, although output remained nonuniform, with brief reversals after phase changes (Supplementary Fig.~11; Supplementary Note~3). Adjusting the voltage waveform applied to the pouches could make contraction more gradual during each pull phase and reduce velocity fluctuations. At \SI{30}{\gram}, a \SI{150}{\milli\second} phase duration gave the highest measured lift speed, whereas \SI{250}{\milli\second} phases advanced further per cycle (Supplementary Fig.~10a,c). With \SI{100}{\milli\second} phases, net lifting was not achieved; adding a \SI{100}{\milli\second} hold after each handoff restored net lifting (Supplementary Fig.~10b,d). With the same estimated charging energy per pull, the larger advance per cycle with \SI{250}{\milli\second} phases reduced the energy per millimetre of lift; relative to pouch charging input, the estimated lifting efficiency was about 2\% at \SI{110}{\gram} (Supplementary Methods, ``Performance metric calculations''); charge recovery and submodules sized to the load could raise it.

By using the load-transfer clutches for both stroke handoff and interaction control, \REMUS{} combines long travel, milliwatt-scale static holding and selectable contact responses. Accumulated travel and the held or yielding state can therefore be chosen separately from the force--stroke response of an individual contractile module. This is relevant to assistive joints, soft grippers and payload-carrying robots that reposition a load, hold it between movements and release or yield during contact.
\section{Methods}

\subsection{Study design and reporting}

The study tested whether allocating motion generation, static load support and yielding across electrically commanded soft modules can deliver long load-bearing travel, low-power static support and selectable interaction modes within one compliant electric muscle architecture. The experimental sequence compared a single-unit \REMUS{} with length-matched and pouch-matched direct electrohydraulic baselines; characterized the electrostatic clutch holding force, switching transients and clutch-only static power; validated module current feedback for threshold-triggered interaction-mode selection; and tested transfer of the same load-path principle to a tendon-routed elbow, a continuous-track crawler, a phase-offset two-stage assembly (\DualREMUS{}) and an elastic-return reset variant.

\subsection{Device fabrication and assembly}

\REMUS{} units were assembled from short-stroke electrohydraulic contractile modules, electrostatic clutches and a shared output carrier. Contractile modules used Peano-HASEL pouches (a planar laminate HASEL geometry)\cite{Kellaris2018} grouped in 2P--3S (linear unit) or 2P--8S (elbow demonstrator) series-parallel arrangements; pouches were fabricated from heat-sealable PET film with screen-printed carbon electrodes and filled with 5~cSt silicone oil as the liquid dielectric. Each electrostatic clutch consisted of an aluminium electrode on a PET substrate, a P(VDF-TrFE-CTFE) terpolymer dielectric layer, an acrylic overlayer and a flexible textile sleeve; it engaged a shared, grounded PET output carrier with an aluminium electrode on each face (\hyperref[fig:figure3]{Fig.~3a}). Return elements reset each contractile branch between pulls; in the linear unit these were printed PLA flexures, and in the crawler they were frame-anchored elastic return bands.

The elbow used two 2P--8S contractile submodules driving an anatomically inspired forearm and hand; the crawler used eight-pouch series contractile elements coupled to clutch pads that engaged a conducting track, which doubled as the locomotion surface and the grounded passive clutch electrode; and the hoist stacked two single \REMUS{} stages in series. Materials, supplier references, hardware inventory and mechanical assembly details are in Supplementary Methods and Supplementary Tables~1 and~2.

\subsection{Electrical drive and control}

Contractile modules and electrostatic clutches were driven by high-voltage linear amplifiers (TREK 610E and PolyK PK-HVA1005, both rated to \SI{10}{\kilo\volt}) under a low-voltage command waveform synthesized on an MCC USB-1208HS-4AO data acquisition module (Measurement Computing). Electrohydraulic drive amplitudes were \SI{6}{\kilo\volt} for fixed-pouch force--stroke characterization, payload-loaded ratcheting, robot demonstrations and the \DualREMUS{} hoist, and \SI{7}{\kilo\volt} for the elbow range-of-motion comparison. The single-unit load tests (\hyperref[fig:figure2]{Fig.~2b},h--j) and the elbow, crawler and hoist demonstrations used clutch voltage magnitudes between \SI{0}{\volt} and \SI{160}{\volt}. Static-hold power measurements compared DC with a \SI{3}{\hertz} square-wave AC drive. Supplementary Fig.~2 shows the ratcheting command sequence. The continuous-track crawler used a \SI{110}{\volt} clutch command at \SI{15}{\hertz} polarity switching with a \SI{1}{\second} controller cycle. The single-unit load tests (\hyperref[fig:figure2]{Fig.~2b},h--j) used four nominal \SI{250}{\milli\second} phases per cycle (Supplementary Note~1). Drive settings and switching periods are summarized in Supplementary Table~3. The \DualREMUS{} experiments used a modular high-voltage switching board (Supplementary Fig.~9).

\subsection{Mechanical characterization}

Force--stroke characterization of direct electrohydraulic topologies and the single-side \REMUS{} 2P--3S contractile branch was performed on a linear-motor force--displacement test system (LinMot) fitted with an in-line load cell (Supplementary Fig.~8). The motor imposed lengthening and shortening ramps at a fixed speed; retained branch counts are listed in Supplementary Table~5. Force traces were baseline-corrected against the pre-motion zero, low-pass filtered at \SI{30}{\hertz} (zero-phase second-order Butterworth) for analysis and at \SI{1}{\hertz} for the plotted curves and branch summaries shown in \hyperref[fig:figure2]{Fig.~2e} and Supplementary Fig.~1. Figure~2e and Supplementary Fig.~1 use shortening branches, each corresponding to one shortening ramp. Branches used for statistical summaries were retained when the smoothed velocity of the motorized test stage exceeded \SI{0.1}{\milli\metre\per\second} for at least \SI{5}{\second}. The above-\SI{6}{\newton} span used in the carrier-bounded envelope comparison is the displacement range over which measured force remained at or above \SI{6}{\newton} within a retained branch; forces are referenced to the specimen at its nominal \SI{1}{\newton} preload before activation.

Payload-loaded ratcheting (\hyperref[fig:figure2]{Fig.~2b},h--j) was recorded on a Baumer laser-displacement setup at \SI{2}{\kilo\hertz} or approximately \SI{500}{\hertz}, depending on the run, with hanging payloads of \SIlist{30;60;110;160;210}{\gram}; retained run counts and analysis windows per payload are in Supplementary Table~5. Phase-duration tests (Supplementary Fig.~10) used the same setup at \SI{30}{\gram}; schedules and analysis windows are given in Supplementary Methods. Electrostatic clutch holding force and voltage--period timing maps (\hyperref[fig:figure3]{Fig.~3f} and Supplementary Fig.~3) were measured on the same force--displacement system with the contractile modules de-energized: clutch voltage was swept from \SI{100}{\volt} to \SI{160}{\volt} across DC and polarity-switching periods of \SIlist{10;50;100}{\milli\second}. Figure~3d,e shows edge-referenced transients of clutches with \SI{30}{\milli\metre} by \SI{40}{\milli\metre} pads at \SI{120}{\volt} and a \SI{10}{\milli\second} polarity-switching period, alongside separately recorded 2P--8S HASEL pull references at \SI{6}{\kilo\volt}. Clutch engagement time used the first \SI{0.5}{\newton} baseline-corrected force crossing; release time used the within-trial 90\,\% force-decay threshold crossing. Clutch-only holding power (\hyperref[fig:figure3]{Fig.~3g}) was computed from synchronized voltage and current over a \SIrange{5}{30}{\second} static-hold analysis window. Full analysis pipelines, filter implementations and retention rules are documented in Supplementary Methods.

\subsection{Demonstration measurements}

The tendon-routed elbow demonstrator (\hyperref[fig:figure4]{Fig.~4a}) coupled a single \REMUS{} unit configured as an artificial biceps to a forearm and hand assembly through its output carrier, which acted as the tendon across the rolling-contact elbow joint. The forearm and hand structures were adapted from openly available anatomical bone models; structural parts were 3D-printed in PLA. The combined mass of the forearm, hand and moving roller was approximately \SI{0.13}{\kilo\gram}, corresponding to a rotational inertia of approximately \SI{0.005}{\kilo\gram\metre\squared} about the elbow. Elbow angles reported in Figs.~2d,~2g and~4a were measured manually from video stills with a three-point angle tool, using the elbow joint centre as the vertex and the fixed upper-arm frame as the zero reference.

Crawler locomotion (\hyperref[fig:figure5]{Fig.~5c}) was quantified from overhead video with an OpenCV-based marker-tracking workflow. The figure trace compares the first \SI{7.3}{\second} for both terrain conditions; the flat-ground travel distance was measured over the full \SI{30.4}{\second} video segment. \DualREMUS{} hoist tests (\hyperref[fig:figure5]{Fig.~5b}) used two single \REMUS{} stages in series, phase-offset by one global phase so that the pull phases of the two stages alternated. Hoist payloads were \SIlist{60;85;110}{\gram}; lifting speeds were extracted directly from recorded output displacement over the first \SI{10}{\second} of each run rather than from step-count estimates. Nominal phase durations for the \DualREMUS{} hoist tests are listed in Supplementary Table~5.

\subsection{Current-based force estimation}

The reflex controller used module current feedback as the estimator input to produce a calibrated estimate of the tensile force carried by the actuator, \(\hat{F}(t)\) (\hyperref[fig:figure4]{Fig.~4b}); synchronized drive-voltage readback recorded the actuation state for verification. The load cell measured actuator-side tensile force for bench calibration. Training data comprised 36 trials acquired on the LinMot force--displacement test system at \SI{3}{\kilo\hertz}, spanning 12 perturbation speeds from \SIrange{1}{50}{\milli\metre\per\second}; the in-line load-cell force served as ground truth. Validation used a three-fold strict holdout split by trial, stratified by perturbation speed so that each fold trained on two trials per speed and tested on one. The reported per-speed errors use the displayed held-out fold-0 sweep; no validation trace was generated by a model trained on that trial.

The bench controller sampled analogue inputs and outputs at \SI{1.5}{\kilo\hertz}, updated its current-derived force estimate at approximately \SI{250}{\hertz} and used a \SI{3}{\newton} threshold for release. The elbow demonstrations used current feedback to switch into full release or supported yield at \SI{600}{\hertz}. The filter settings, estimator architecture and training are described in Supplementary Methods. Supplementary Data~2 gives the RMSE and sample count for each speed in Supplementary Fig.~4.

\subsection{Modelling and data analysis}

A reduced-order model of the \DualREMUS{} speed gain projected single-stage characterization to a stacked configuration by accounting for stage self-weight and non-ideal stage coordination; the derivation, parameter list and model--data comparison are in Supplementary Note~4 and Supplementary Fig.~5c,d. Time-series signals were synchronized to the command waveform and analysed using the panel-specific procedures described here and in Supplementary Methods. Displacement-per-step values in \hyperref[fig:figure2]{Fig.~2i} were extracted by detecting per-step rises in the smoothed laser-displacement trace; per-cycle window definitions and edge-event exclusion rules are in Supplementary Methods.

Normalized output speed is \(100\bar{v}/(N L_\mathrm{ref})\), expressed in \si{\percent\per\second}, where \(\bar{v}\) is the mean output speed, \(N\) is the number of \REMUS{} stages in series and \(L_\mathrm{ref}=\SI{249.6}{\milli\metre}\) is the length reference per stage, equal to the matched relaxed length of the single \REMUS{} (baseline length in \Cref{fig:figure2}e; Supplementary Note~2).

\subsection{Statistics and reproducibility}

Quantitative results are reported as mean \(\pm\) standard deviation (s.d.) across the retained replicates indicated in each figure, where the statistical unit is defined per experiment as a specimen, force--stroke branch, run, cycle, step, speed segment or video. No inferential statistical tests were performed and no P values are reported. Sample sizes, retained trial counts, analysis windows, edge-event exclusion rules and per-panel statistical units are catalogued in Supplementary Table~5 and in the protocol-specific sections of Supplementary Methods. No data points were excluded from analysis except via the predefined branch, cycle and edge-event criteria described per experiment or the estimator-validation subset and window described in Supplementary Methods.

\section{Data availability}

Supplementary Data~1 (workbook) and 2 (CSV tables) are available on Zenodo\cite{KazemipourSourceData2026}. They contain the plotted values and trial-level summaries, including the peak holding force from each clutch trial. The archive also contains the available experimental recordings, frame-by-frame crawler coordinates and processing notes. Data enquiries should be addressed to R.K.K. (\href{mailto:rkk@ethz.ch}{rkk@ethz.ch}).

\section{Code availability}

The publicly available code for this study consists of the source-data processing and plotting scripts, available on Zenodo\cite{KazemipourSourceData2026} under the MIT Licence.

\authorheading{Acknowledgements}
The authors thank Piezotech/Arkema for the P(VDF-TrFE-CTFE) terpolymer used to fabricate the electrostatic clutches and Alberdingk Boley for the ALBERDINGK AC 3600 acrylic dispersion. The authors also thank Stephan-Daniel Gravert and Deniz Albayrak for helpful discussions.

\authorheading{Funding}
This work was supported by the Swiss National Science Foundation (SNSF) project grant no.~200021\_215489 (``Electrostatic Muscles with High-Power and Force-Control for Musculoskeletal Robots''), by ETH Zurich research grant ETH-17\,22-1 (``Optimizing Fluidic Soft Robots with Differentiable, Multiphysics-Informed Neural Networks''), and by a Swiss Government Excellence Scholarship (FCS/ESKAS) from the State Secretariat for Education, Research and Innovation (SERI) to A.K.

\authorheading{Author contributions}
Conceptualization: A.K., R.H. and R.K.K. Methodology and system design: A.K., M.S., R.H., T.J.K.B. and L.S. Crawler concept and idea: A.K. Crawler design, fabrication and experiments: L.S. Elbow demonstration design and fabrication: T.J.K.B. Elbow and reflex experiments: A.K. Clutch characterization: M.S. \REMUS{} characterization, self-sensing and \DualREMUS{} experiments: A.K. Investigation: A.K., M.S. and L.S. Formal analysis: A.K. and M.S. Funding acquisition: A.K. and R.K.K. Project administration and supervision: R.K.K. Writing~-- original draft: A.K. Writing~-- review and editing: A.K., T.J.K.B., R.H. and R.K.K.

\authorheading{Competing interests}
The authors declare no competing interests.

\authorheading{Additional information}
The Supplementary Information and movies cited here accompany the journal submission. Correspondence and requests for materials should be addressed to R.K.K.

\end{document}